\documentclass[10pt,twocolumn,letterpaper]{article}

\usepackage{wacv}
\usepackage{balance}
\usepackage{float}
\usepackage[accsupp]{axessibility}

\usepackage{tikz}
\usetikzlibrary{backgrounds,positioning,fit,arrows.meta,calc}
\usepackage{placeins}
\definecolor{wacvblue}{rgb}{0.21,0.49,0.74}
\usepackage[pagebackref,breaklinks,colorlinks,allcolors=wacvblue]{hyperref}

\def\wacvPaperID{*****}
\def\confName{WACV}
\def\confYear{2027}

\title{{\normalfont\normalsize\itshape Accepted to the 1st Workshop on Human-Centric Open-World Understanding and Reasoning (HOUR) at WACV 2027}\\[1.2em]
Do Absolute Head-Pose Angles Help Fatigue Detection on Unseen Recordings and Drivers?}

\author{
Md Sharmon Hossain Arnob, \! Susmita Biswas Bristy, \! Judith N. Njoku, \! and \! Diksha Shukla\\
EECS, University of Wyoming, Laramie, WY, USA\\
{\small\texttt{\{marnob, sbristy, jnjoku, dshukla\}@uwyo.edu}}
}

\begin{document}
\maketitle

%%%%%%%%%%%%%%%%%%%%%%%%%%%%%%%%%%%%%%%%%%%%%%%%%%%%%%%%%%%%%%%%%%%%%%%%%%%%%%
\begin{abstract}
Camera-based driver fatigue detection systems commonly rely on eye aspect ratio (EAR), mouth aspect ratio (MAR), and head pose, yet they are often evaluated by randomly splitting frames, allowing frames from the same recording to appear in both training and testing.
This study investigates whether absolute head-pose angles help fatigue detection on unseen recordings and drivers using 609,068 frames from 178 processed video files in the UTA Real-Life Drowsiness Dataset (UTA-RLDD).
A Random Forest was trained on seven combinations of EAR, MAR, and head-pose angles under random-frame, recording-held-out, and subject-held-out evaluation, supported by additional classifiers, temporal modeling, feature-importance analysis, external testing, repeated grouped partitions, alternative angle encodings, and identity probes.
Under random-frame splitting, adding head pose to EAR and MAR increased balanced accuracy from 54.46\% to 88.12\%.
In the main recording- and subject-held-out partitions, the corresponding scores were 47.22\% and 50.70\%, compared with 50.52\% and 53.35\% for EAR + MAR; both representations therefore remained near chance.
Across six partitions for each grouped protocol, head pose reduced recording-held-out performance every time and produced no consistent benefit on unseen drivers. Alternative angle encodings yielded similar results, while head pose identified recordings substantially better than EAR + MAR. These findings support a recording-specific explanation for the random-frame gain and show that feature usefulness should be evaluated using partitions that reflect the intended deployment setting. Code: \href{https://github.com/msh-arnob/headpose-fatigue-grouped-evaluation}{https://github.com/msh-arnob/headpose-fatigue-grouped-evaluation}
\end{abstract}

%%%%%%%%%%%%%%%%%%%%%%%%%%%%%%%%%%%%%%%%%%%%%%%%%%%%%%%%%%%%%%%%%%%%%%%%%%%%%%
%%%%%%%%%%%%%%%%%%%%%%%%%%%%%%%%%%%%%%%%%%%%%%%%%%%%%%%%%%%%%%%%%%%%%%%%%%%%%%
\vspace{-2pt}\section{Introduction}
\label{sec:introduction}

% Background
Driver fatigue reduces alertness, slows responses, and impairs decision making, and it remains a common contributor to road accidents.
In a national survey, 43.2\% of drivers reported having fallen asleep or nodded off while driving at least once~\cite{aaa2015drowsy}.
Camera-based monitoring offers a non-contact way to detect fatigue from facial behavior.
Most landmark-based systems summarize the face with three groups of measurements: eye aspect ratio (EAR) for eyelid opening~\cite{soukupova2016realtime}, mouth aspect ratio (MAR) for yawning~\cite{florez2024realtime}, and head pose for nodding and orientation.
These measurements indicate fatigue only indirectly, so their usefulness must be demonstrated on the drivers and recording conditions a deployed system will encounter.

% Previous work and gap
Systems built on these measurements often report very high accuracy, reaching 99\% on the NTHU Driver Drowsiness Detection (NTHU-DDD) dataset~\cite{albadawi2023realtime} and 98.89\% on the UTA Real-Life Drowsiness Dataset (UTA-RLDD)~\cite{essahraui2025realtime}.
Such results depend heavily on how data are partitioned.
When frames are split at random, nearly identical frames from the same recording appear in both training and test sets, which can make accuracy appear higher than it would be for new drivers~\cite{kapoor2023leakage,ajayi2026subject}.
Studies that do hold out drivers report considerably lower figures~\cite{vora2018driver,ghoddoosian2019utarldd}.
However, because these studies differ in datasets, features, models, and evaluation units, they cannot isolate the effect of the split itself.
Nor do they show \emph{which} features are responsible, or whether a feature that appears useful under random splitting retains any value when the recording or driver is new.
This matters for system design: if one feature group accounts for most of the apparent performance, researchers may prioritize it on the basis of evidence that does not transfer.

% Objective
This paper therefore asks a focused question: \textit{does head pose help fatigue detection on unseen recordings and drivers?}
To answer it, we train classifiers on the UTA-RLDD dataset using the same features, model settings, and data throughout, and change only how the data are split: by random frames, by held-out recordings, or by held-out drivers.
Holding feature extraction and the Random Forest configuration fixed allows us to associate performance differences with the evaluation protocol rather than with changes in the modeling pipeline. Because the protocols contain different test observations, subjects, and class proportions, however, the comparison is not a paired causal estimate of the split alone.

% Contributions
This study makes three contributions.
\textbf{\emph{First}}, we compare all seven combinations of EAR, MAR, and absolute head-pose angles under three evaluation protocols and show that sensitivity to the evaluation protocol is concentrated in the feature sets containing head pose.
\textbf{\emph{Second}}, we examine this result from several directions, using five classifiers, training and held-out feature importance, Bi-LSTM checkpoint selection, and external testing on the NTHU-DDD dataset. \textbf{\emph{Third}}, we show that common sources of evidence for feature usefulness, namely random-frame accuracy, training impurity importance, and random-window validation loss, all favored head pose, while held-out evaluation did not.

% Results
Within the tested pipeline, we find no evidence that adding the evaluated head-pose representation improves performance on unseen recordings or drivers.
Adding head pose to EAR and MAR raises Random Forest balanced accuracy from 54.46\% to 88.12\% under random-frame splitting, but produces no observed improvement once complete recordings or drivers are held out.
The same pattern appears in the tree-based models but not in the linear ones, and head pose receives the highest training importance while making no measurable contribution on held-out drivers.
These conclusions apply to the absolute Euler-angle representation we tested, and other representations of head orientation may behave differently.

%%%%%%%%%%%%%%%%%%%%%%%%%%%%%%%%%%%%%%%%%%%%%%%%%%%%%%%%%%%%%%%%%%%%%%%%%%%%%%
\section{Related Work}
\label{sec:related}

\paragraph{Facial indicators of fatigue.}
EAR was introduced by Soukupov\'a and \v{C}ech as a compact landmark-based measure of eyelid opening for real-time blink detection~\cite{soukupova2016realtime}.
MAR variants similarly quantify mouth opening to capture yawning, although landmark choices and normalizations differ across implementations~\cite{florez2024realtime}.
Head pose is commonly added to capture nodding and changes in orientation, typically estimated by fitting facial landmarks to a generic three-dimensional face model.
These measurements are not without limitations: recent work shows that conventional EAR varies with viewpoint and proposes a geometry-aware eyelid angle as a more stable alternative~\cite{wolter2025blinking}.

\paragraph{Fatigue datasets and reported performance.}
The NTHU-DDD dataset introduced challenging driving scenarios, including infrared night-time footage, together with a hierarchical temporal deep belief network~\cite{weng2016nthuddd}.
The UTA-RLDD dataset later provided about 30 hours of video from 60 participants in alert, low-vigilance, and drowsy states, recorded on participants' own devices~\cite{ghoddoosian2019utarldd}.
Its authors also proposed a temporal baseline and reported 65.2\% video-level accuracy for three classes under a subject-based protocol.
Subsequent landmark-based systems report much higher figures.
Albadawi \etal~report 99\% accuracy on the NTHU-DDD dataset~\cite{albadawi2023realtime}, deriving frame labels by thresholding EAR, MAR, and head angle while also using EAR and MAR as classifier inputs, and splitting the data 70/30 without clearly stating whether frames from the same driver are kept on one side of the split.
Essahraui \etal~report 98.89\% on the UTA-RLDD dataset using a $k$-nearest-neighbor classifier~\cite{essahraui2025realtime}.
These results are not direct baselines for our study, because their label construction, prediction units, and partitions differ from ours.

\paragraph{Subject-independent evaluation and leakage.}
Grouped validation is recommended whenever observations share temporal, spatial, or hierarchical structure~\cite{roberts2017crossvalidation}, and leakage between training and test data is a recurring source of irreproducible results across machine learning~\cite{kapoor2023leakage}.
Models can also succeed through cues that are predictive within a benchmark but do not generalize beyond it~\cite{geirhos2020shortcut}.
In human-centered vision, subject-independent partitions are standard practice; in 3D and 4D facial-expression recognition, for example, a 10-fold protocol ensures that no subject appears in both training and testing~\cite{behzad2025facet}.
The cost of ignoring this has been measured in a related driver task: Vora \etal~report 98.7\% gaze-zone accuracy when the same drivers appear in training and testing, falling to 82.5\% on different drivers~\cite{vora2018driver}.
In drowsiness detection specifically, Ajayi \etal~warn that random partitions may introduce ``subject identity leakage, resulting in overly optimistic estimates,'' and propose a subject-independent temporal framework evaluated with leave-one-driver-out validation~\cite{ajayi2026subject}.

\paragraph{Feature importance.}
Random Forest impurity importance, computed from training data, is widely used to rank features, but it is known to be biased towards certain variable types~\cite{strobl2007bias}.
Training importance may therefore not reflect a feature's usefulness on new data, which motivates comparing it with importance measured on held-out groups.

Our work combines these threads at the feature level.
We examine which facial feature group is most sensitive to the evaluation protocol within one controlled pipeline, and whether training-based evidence for that feature agrees with held-out evidence.
%%%%%%%%%%%%%%%%%%%%%%%%%%%%%%%%%%%%%%%%%%%%%%%%%%%%%%%%%%%%%%%%%%%%%%%%%%%%%%
\section{Methodology}
\label{sec:method}

\begin{figure*}[!t]
\centering
\includegraphics[width=0.767\textwidth]{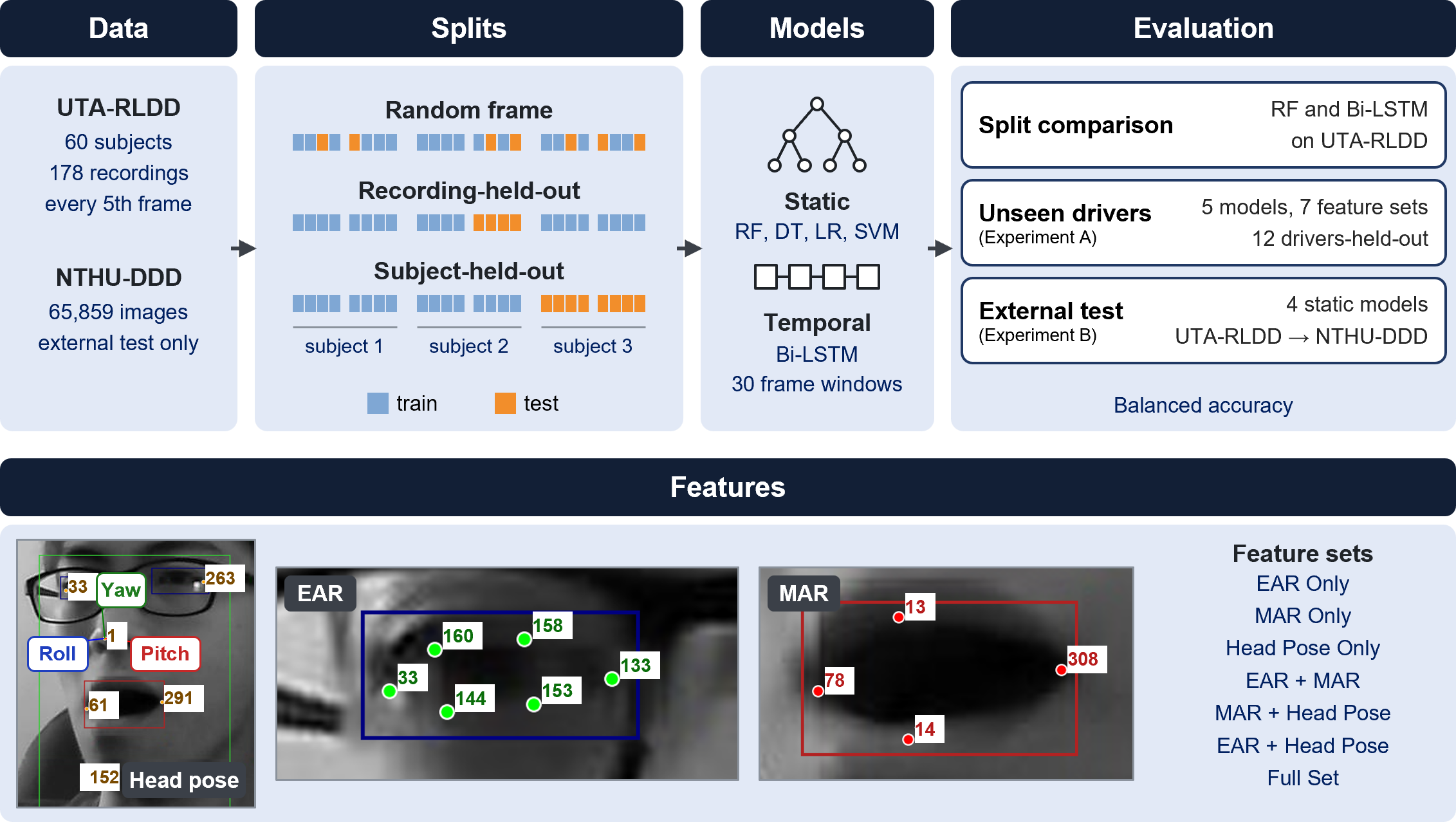}
\caption{Overview of the datasets, evaluation splits, models, and facial features. RF: Random Forest; DT: Decision Tree; LR: Logistic Regression; SVM: Linear SVM.}
\label{fig:overview}
\end{figure*}

Figure~\ref{fig:overview} summarizes the study design.
In the primary protocol comparison, feature extraction, Random Forest settings, and the UTA-RLDD source data remain fixed; only the partitioning protocol changes. Supporting experiments examine model class, temporal modeling, feature importance, and external transfer.

\subsection{Data and prediction task}

The UTA-RLDD dataset contains recordings from 60 participants, each intended to contribute one video in each of three states: alert, low vigilance, and drowsy~\cite{ghoddoosian2019utarldd}.
Our extracted dataset contains 609,068 frames from 178 processed video files, sampled at every fifth frame.
Five of the 180 intended recording sessions are absent, while three drowsy sessions are each stored as two files.
The dataset therefore contains 178 processed files representing 175 available sessions.
Throughout the paper, a \emph{recording} refers to one continuous video file of one participant in one labeled state, and each processed file is treated as a separate recording unit during partitioning and analysis.
The processed table retains frames for which the facial measurements were successfully extracted; the original number and temporal distribution of failed detections were not preserved.

We merge the low-vigilance and drowsy recordings into a single reduced-alertness class, referred to as \emph{drowsy}, and compare it with the alert recordings.
Each frame inherits the label of its recording, so a frame labeled drowsy need not show closed eyes or a yawn.
The task therefore measures agreement with recording-level states, not verified frame-level fatigue events.
About 66.9\% of frames belong to the drowsy class.

For external evaluation, we use a processed binary export derived from the NTHU-DDD dataset~\cite{weng2016nthuddd}.
The images were processed using the same MediaPipe landmark, EAR/MAR, and PnP head-pose pipeline used for UTA-RLDD.
The export contains 65,859 images for which face extraction succeeded: 36,021 drowsy and 29,838 alert images.
Classifiers trained on UTA-RLDD are applied to these images without refitting.
Because our processed feature table does not retain the image file names, which encode subject and scenario, we use only static classifiers and interpret the results as a transfer diagnostic rather than a directly comparable NTHU-DDD benchmark.

\subsection{Facial measurements}

MediaPipe Face Mesh with iris refinement is applied to each retained frame~\cite{kartynnik2019facemesh,lugaresi2019mediapipe}.
EAR is the ratio of vertical to horizontal eye opening~\cite{soukupova2016realtime}:
\begin{equation}
EAR = \frac{\|p_2-p_6\|+\|p_3-p_5\|}{2\|p_1-p_4\|},
\label{eq:ear}
\end{equation}
where $p_1$ to $p_6$ correspond to MediaPipe indices 33, 160, 158, 133, 153, and 144 for one eye and 362, 385, 387, 263, 373, and 380 for the other.
The two eye values are averaged.
MAR measures inner-mouth opening:
\begin{equation}
MAR = \frac{\|p_{13}-p_{14}\|}{\|p_{78}-p_{308}\|},
\label{eq:mar}
\end{equation}
where the subscripts denote MediaPipe landmark indices.

Head pose is estimated by solving a Perspective-n-Point problem between six landmarks (nose tip, chin, eye corners, and mouth corners; indices 1, 152, 33, 263, 61, and 291) and a generic three-dimensional face model~\cite{mallick2016headpose}.
The camera intrinsics are approximated from the image size, since calibration data are unavailable, and the solution is converted to pitch, yaw, and roll in degrees.
The angles are used as extracted, without unwrapping, so pitch values cluster near $\pm180^\circ$.
Our conclusions therefore concern this absolute Euler-angle representation.

The three feature groups yield seven non-empty combinations, all of which are evaluated; the Full Set contains five inputs.
The analysis is exploratory, and the comparisons were not preregistered.

\subsection{Evaluation protocols}
\label{sec:partitions}

Table~\ref{tab:partitions} specifies the three partitions.
\emph{Random-frame} splitting assigns 80\% of frames to training and 20\% to testing, so every recording contributes frames to both sets.
\emph{Recording-held-out} splitting assigns 20\% of complete recordings to testing.
No recording appears in both sets, but 24 of the 26 test drivers have other recordings in training, so this protocol mainly tests new recordings of familiar drivers.
\emph{Subject-held-out} splitting uses an 80/20 subject-level partition, reserving all recordings of 12 drivers (IDs 1, 4, 7, 14, 20, 21, 42, 50, 51, 53, 55, and 59) and training on the remaining 48.
It is the only protocol that supports claims about unseen drivers.

The random-frame and recording-held-out partitions use seed 42.
All three protocols use single splits rather than cross-validation folds.
The recording- and subject-held-out test sets contain 76.79\% and 67.44\% drowsy frames, respectively, so their scores need not form an ordered progression in difficulty.

\begin{table}[t]
\centering
\small
\caption{Training and test composition of the three evaluation splits.}
\label{tab:partitions}
\resizebox{\columnwidth}{!}{%
\begin{tabular}{lrrr}
\toprule
 & Random frame & Recording held out & Subject held out \\
\midrule
Frames         & 487,254/121,814 & 490,625/118,443 & 474,520/134,548 \\
Recordings     & 178/178         & 142/36          & 142/36 \\
Drivers        & 60/60           & 58/26           & 48/12 \\
Shared drivers & 60              & 24              & 0 \\
\bottomrule
\end{tabular}
}
\end{table}

\subsection{Models and training}

The primary model is a scikit-learn Random Forest~\cite{breiman2001random,pedregosa2011scikit} with 100 trees, Gini impurity, seed 42, no class weighting, and otherwise default settings.
Its configuration is kept fixed so that feature and protocol comparisons are made with the same classifier.
For comparison, we also fit a Decision Tree~\cite{breiman1984cart}, Logistic Regression~\cite{cox1958regression}, and Linear SVM~\cite{cortes1995support}.
A new model is fitted for every feature set and partition.
Subject and recording identifiers are used only to construct partitions and are never classifier inputs.

The temporal model consists of a bidirectional LSTM with 64 units, an LSTM with 32 units, dropout of 0.3 after each recurrent layer, a 16-unit ReLU layer, and a sigmoid output~\cite{hochreiter1997long,schuster1997bidirectional}.
It is trained with Adam~\cite{kingma2015adam}, binary cross-entropy, a batch size of 256, and 20 epochs.
The model uses the same 12 test subjects as the static classifiers, with eight further subjects (24, 30, 35, 37, 38, 49, 54, and 58) reserved for validation and the remaining 40 used for training.
A min--max scaler is fitted on the training subjects only and applied unchanged to the validation and test data.
Each input contains 30 consecutive retained frames from one recording, extracted with a stride of one, giving 381,894 training, 88,366 validation, and 133,468 test windows.
Windows are constructed separately within recordings and never cross recording boundaries.
Because every fifth source frame is retained, each window spans 150 source frames; its duration in seconds varies with the frame rate of each recording.
Because failed detections and source timestamps were not retained, adjacent observations may also span unequal time intervals.

All seven feature sets were trained with this architecture.
We focus on EAR + MAR and the Full Set, which form the central comparison without and with head pose.
The original runs were evaluated at epoch 20.
To test sensitivity to checkpoint selection, both configurations were retrained once with identical settings, and we evaluate the epoch-20 model alongside the checkpoint with the lowest validation loss.
No test labels are used for checkpoint selection.

For the random-window diagnostic, overlapping windows are generated before random partitioning, so windows sharing source frames can occur in different partitions.
The scaler is fitted on the complete feature table before partitioning.
Together, these choices introduce information from the evaluation data into preprocessing and make the protocol deliberately optimistic.
We therefore use this result only to contrast its validation behavior with subject-held-out validation, not as a deployment-oriented estimate.

\subsection{Metrics and uncertainty}

Balanced accuracy (BA) is the primary metric:
\begin{equation}
\mathrm{BA} = \frac{1}{2}\left(\frac{TP}{TP+FN} + \frac{TN}{TN+FP}\right),
\label{eq:balanced-accuracy}
\end{equation}
where drowsy is the positive class.
It gives equal weight to both classes, so predicting drowsy for every observation yields 50\% balanced accuracy, even though ordinary accuracy on the subject-held-out test set would be about 67.4\%.

For selected subject-held-out comparisons, we resample the 12 test subjects with replacement 10,000 times, pool their confusion counts, and report 95\% percentile intervals.
Paired comparisons use the same resampled subjects for both models.
These intervals are conditional on the fitted models and chosen test subjects and do not capture variation from model retraining or alternative partitions.

Feature importance is measured in two ways for the subject-held-out Full Set Random Forest.
Impurity importance is computed from the training data, and permutation importance is computed as the drop in held-out balanced accuracy when each feature is shuffled.
Comparing the two shows whether the features used most during training also support prediction on unseen drivers.
Permutation importance is computed using 10 independent shuffles per feature.
Figure~\ref{fig:feature_importance} reports the mean and standard deviation, with standard deviations ranging from 0.04 to 0.12 percentage points. We interpret these values descriptively rather than as inferential estimates.
%%%%%%%%%%%%%%%%%%%%%%%%%%%%%%%%%%%%%%%%%%%%%%%%%%%%%%%%%%%%%%%%%%%%%%%%%%%%%%

\section{Results and Discussion}
\label{sec:results}

\subsection{Protocol sensitivity is concentrated in head-pose features}
\label{sec:res-feature}

\begin{table}[t]
\centering
\small
\caption{Random Forest balanced accuracy (\%) across feature sets and evaluation splits.}
\vspace{-4pt}
\label{tab:rf}
\begin{tabular}{lrrr}
\toprule
Feature set & Random & Recording & Subject \\
            & frame  & held out  & held out \\
\midrule
EAR Only        & 52.45 & 51.26 & 52.63 \\
MAR Only        & 50.55 & 50.07 & 49.96 \\
EAR + MAR       & 54.46 & 50.52 & 53.35 \\
\midrule
Head Pose Only  & 79.46 & 48.23 & 50.62 \\
MAR + Head Pose & 83.69 & 48.07 & 49.04 \\
EAR + Head Pose & 86.31 & 48.17 & 51.26 \\
Full Set        & 88.12 & 47.22 & 50.70 \\
\bottomrule
\end{tabular}
\end{table}

Table~\ref{tab:rf} reports Random Forest balanced accuracy for every feature set under each protocol.
The three feature sets without head pose score between 49.96\% and 54.46\% under every protocol and vary by less than four points.
Every feature set containing head pose scores between 79.46\% and 88.12\% under random-frame splitting, but only between 47.22\% and 51.26\% under either grouped protocol.
Adding head pose to EAR + MAR raises random-frame balanced accuracy by 33.66 points, but changes it by $-3.30$ points under recording holdout and $-2.65$ points under subject holdout.

Under subject holdout, the Full Set scores 50.70\% (95\% interval: 42.19--59.03\%), while EAR + MAR scores 53.35\% (50.53--56.15\%).
Adding head pose changes balanced accuracy by $-2.65$ points (95\% interval: $-9.62$ to 4.32).
Because the interval includes both modest improvement and deterioration, head pose neither measurably helps nor measurably harms performance on these held-out drivers.
The large random-frame gain is therefore absent under both grouped protocols.
Because grouped performance remains close to chance, however, these results do not determine whether a stronger transferable representation would benefit from appropriately encoded head pose.

Recording holdout shows an additional pattern.
Every feature set containing head pose falls slightly below the 50\% reference in the main partition (47.22--48.23\%), while none of the sets without head pose does (50.07--51.26\%).
Appendix~\ref{sec:s6} evaluates five additional partitions, giving six partitions in total for each grouped protocol. Adding head pose reduces recording-held-out balanced accuracy in every evaluated partition, whereas its subject-held-out effect ranges from $-2.65$ to $+2.65$ points.
Recentered-pitch and sine/cosine encodings produce similar results, showing that the grouped results are not specific to the main partition and that pitch wraparound does not explain the random-frame gain.

\subsection{Protocol sensitivity differs across model classes}
\label{sec:res-capacity}

\begin{figure*}[t]
\centering
\includegraphics[width=0.78\textwidth]{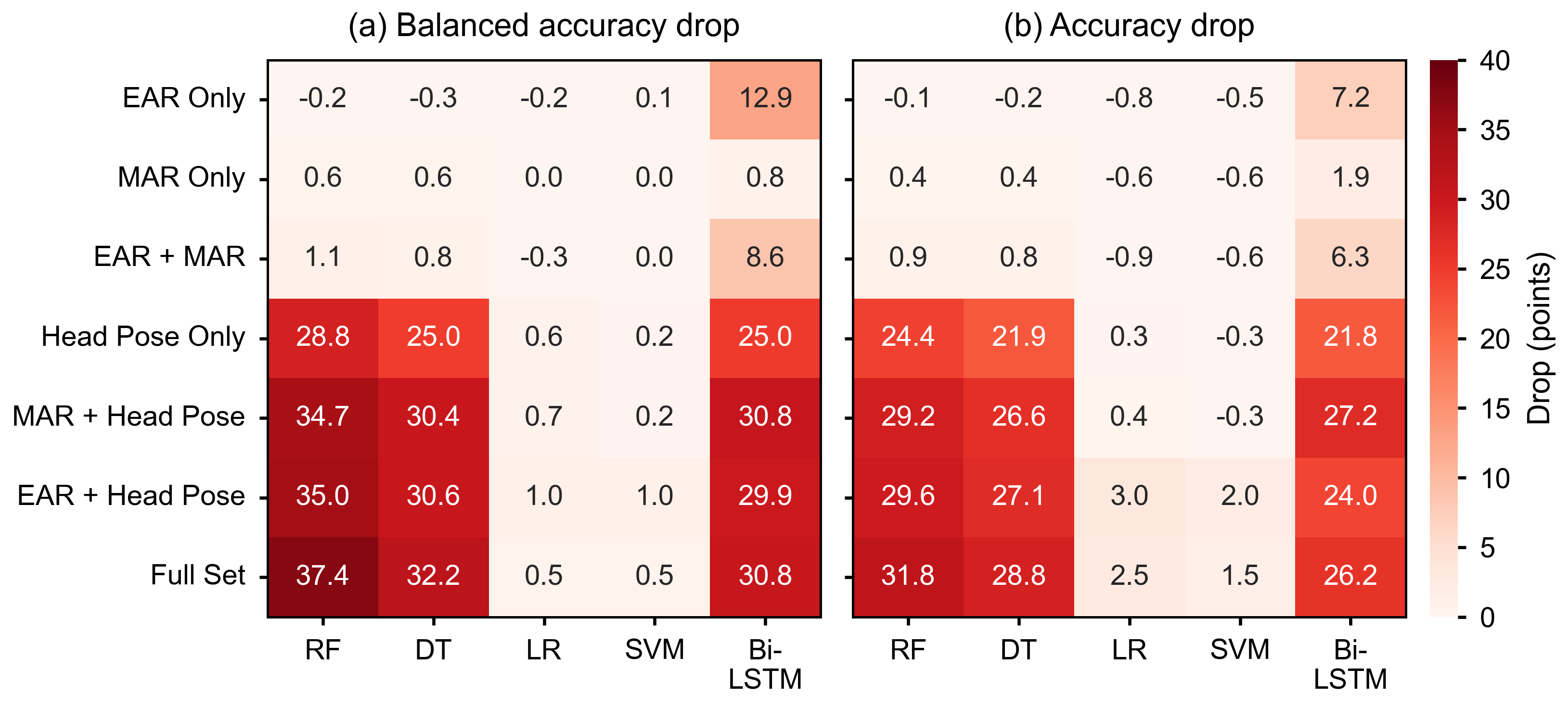}
\caption{Drop in (a) balanced accuracy and (b) accuracy, in points, from random splitting (random-frame; random-window for the Bi-LSTM) to subject holdout. RF: Random Forest; DT: Decision Tree; LR: Logistic Regression; SVM: Linear SVM.}
\label{fig:split-drop}
\end{figure*}

Figure~\ref{fig:split-drop} extends the protocol comparison to all five models.
For feature sets containing head pose, the Random Forest loses 28.8--37.4 balanced-accuracy points and the Decision Tree loses 25.0--32.2 points when moving to subject holdout.
Logistic Regression and Linear SVM change by at most 1.0 point for every feature set, but remain close to chance under random splitting.

The random-frame benefit of head pose therefore depends on model class.
Tree-based models obtain large gains from head pose under random-frame evaluation, whereas the linear models obtain no such gains under either protocol.
The apparent stability of the linear models should not be interpreted as robustness because, as Section~\ref{sec:res-collapse} shows, they predict almost every held-out observation as drowsy.
This model-class difference is consistent with flexible models exploiting recording-specific regions of the absolute pose space.
Appendix~\ref{sec:s7} tests this explanation directly: head pose identifies the recording of a frame with 52.66\% accuracy, compared with 9.35\% for EAR + MAR and a 1.12\% most-frequent-recording baseline.
The Bi-LSTM also shows drops of 25.0--30.8 points for pose-containing feature sets, but its random-window baseline permits heavily overlapping windows to cross partitions and therefore cannot isolate the effect of subject overlap.

\subsection{Training importance disagrees with held-out importance}
\label{sec:res-importance}

\begin{figure*}[t]
\centering
\includegraphics[width=0.68\linewidth]{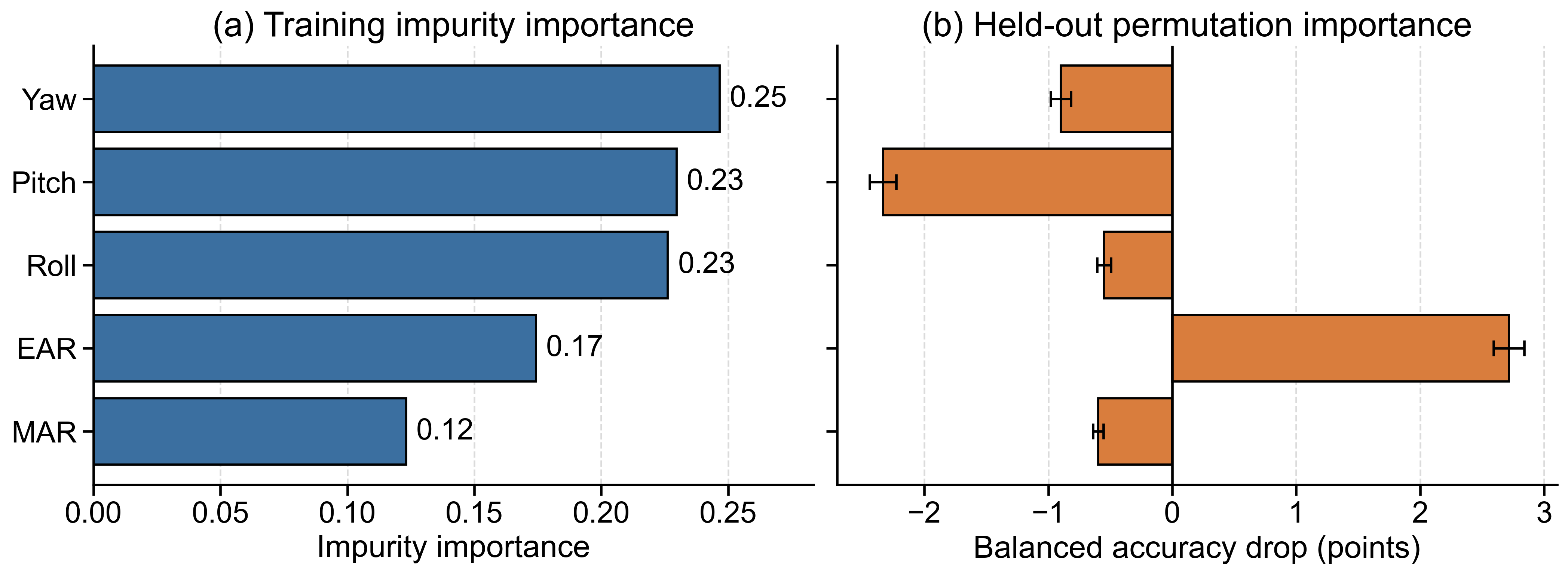}
\caption{Random Forest feature importance under subject-held-out evaluation.}
\label{fig:feature_importance}
\end{figure*}

Figure~\ref{fig:feature_importance} compares two views of the same subject-held-out Random Forest.
On the training data, yaw (0.25), pitch (0.23), and roll (0.23) receive the highest impurity importance, ahead of EAR (0.17) and MAR (0.12).
On held-out subjects, shuffling any pose angle does not reduce balanced accuracy, and shuffling pitch increases it by 2.33 points.
EAR is the only feature whose shuffling reduces held-out balanced accuracy in this analysis.

The features with the greatest training impurity importance therefore provide no positive permutation importance on held-out subjects, whereas EAR shows the largest positive held-out permutation importance.
Impurity importance reflects how often a feature contributes to splits in the fitted trees, not whether it supports prediction on new drivers, and it can favor certain variable types~\cite{strobl2007bias}.
Relying on training importance alone would therefore identify head pose as the most valuable input, a conclusion unsupported by the held-out evidence.

\subsection{Temporal results depend on the validation unit}
\label{sec:res-validation}

\begin{figure*}[t]
\centering
\includegraphics[width=0.6801\linewidth]{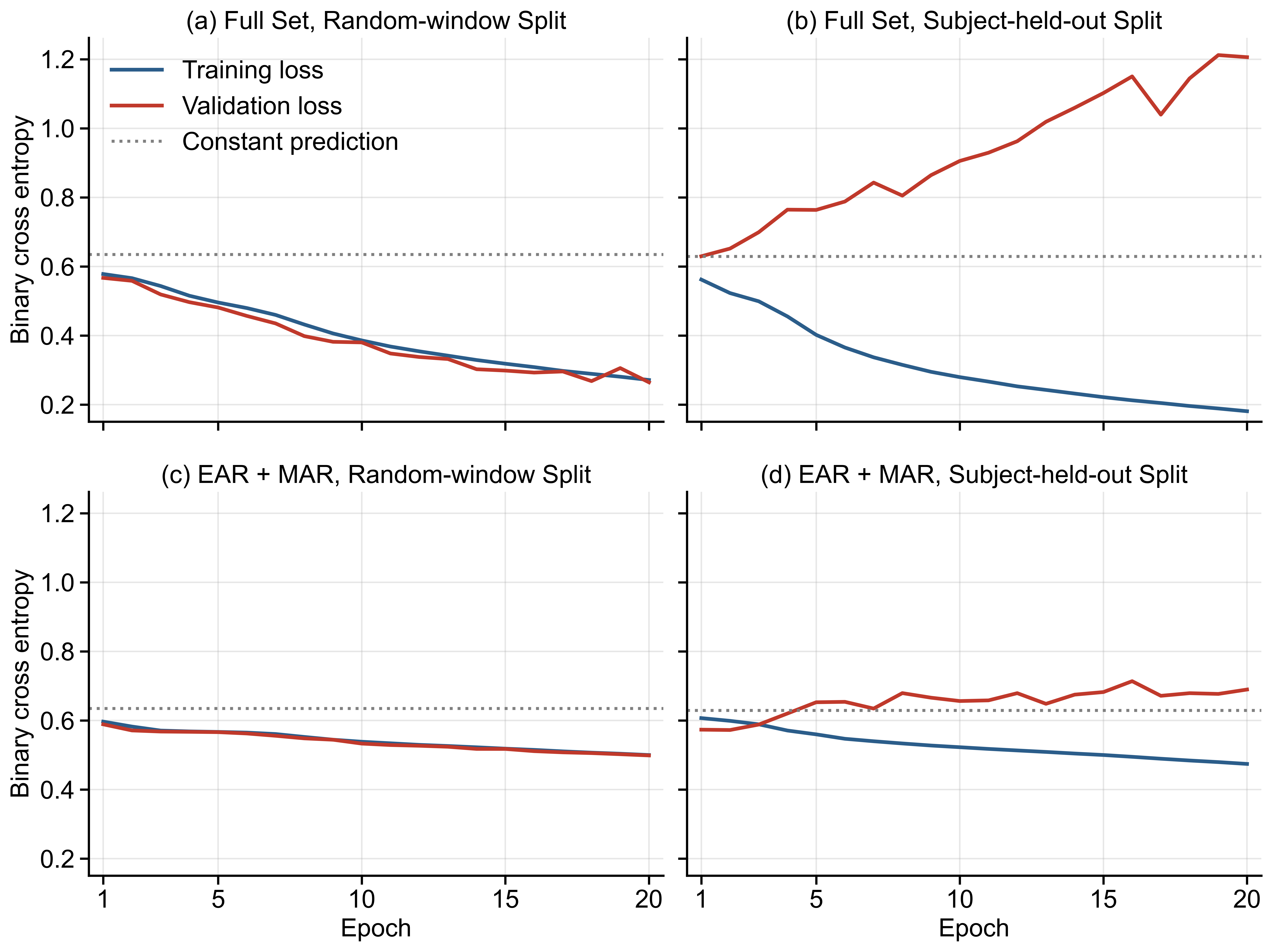}
\caption{Bi-LSTM loss curves under random-window and subject-held-out evaluation.}
\label{fig:training_losses}
\end{figure*}

\begin{table}[t]
\centering
\small
\caption{Subject-held-out Bi-LSTM balanced accuracy (\%) by checkpoint.}
\label{tab:temporal}
\begin{tabular}{lrr}
\toprule
Checkpoint & EAR + MAR & Full Set \\
\midrule
Original, epoch 20          & 58.32 & 56.22 \\
Rerun, epoch 20             & 58.43 & 52.87 \\
Rerun, selected checkpoint  & 50.00 & 49.23 \\
Selected epoch              & 2     & 1 \\
\bottomrule
\end{tabular}
\end{table}

Figure~\ref{fig:training_losses} shows that validation behavior changes with the evaluation unit.
Under random-window splitting, Full Set validation loss falls with training loss.
Under subject holdout, it rises from the first epoch and ends above the constant-prediction reference while training loss continues to fall.
For EAR + MAR, subject-held-out validation loss remains near the constant-prediction reference.
The train--validation gap is therefore larger with head pose than without it.

Table~\ref{tab:temporal} shows the effect on model selection.
The epoch-20 EAR + MAR model reaches 58.32\% (interval: 52.15--64.44\%), 4.97 points above the corresponding Random Forest (paired interval: 1.16--8.72).
However, the validation-selected checkpoint from a nominally identical rerun occurs at epoch 2 and predicts every test sequence as drowsy, scoring 50.00\%.
The Full Set checkpoint occurs at epoch 1 and scores 49.23\%.
Its epoch-20 score also changes from 56.22\% to 52.87\% between nominally identical runs, indicating unresolved training nondeterminism.
We therefore treat the temporal result as supporting evidence rather than a principal finding. Results for all seven Bi-LSTM feature sets and the remaining training curves are provided in Table~\ref{tab:s3} and Figure~\ref{fig:s4} of the appendix.

\subsection{Majority-class bias on new drivers and new data}
\label{sec:res-collapse}

\begin{figure}[t]
\centering
\includegraphics[width=0.802\linewidth]{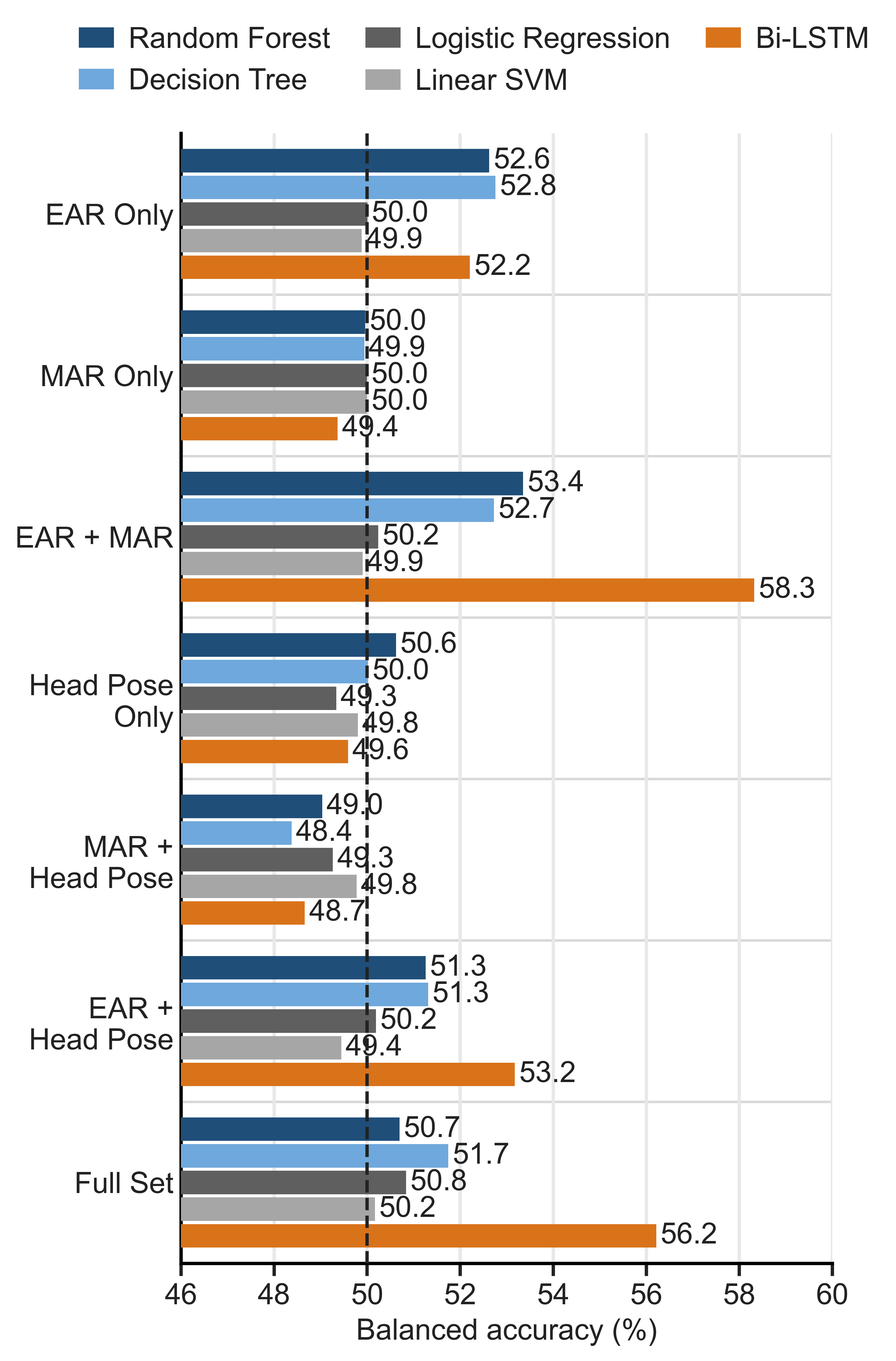}
\caption{Subject-held-out balanced accuracy across models and feature sets on UTA-RLDD.}
\label{fig:heldout_models}
\end{figure}

\begin{figure}[t]
\centering

\vspace{40pt}
\includegraphics[width=0.907\linewidth]{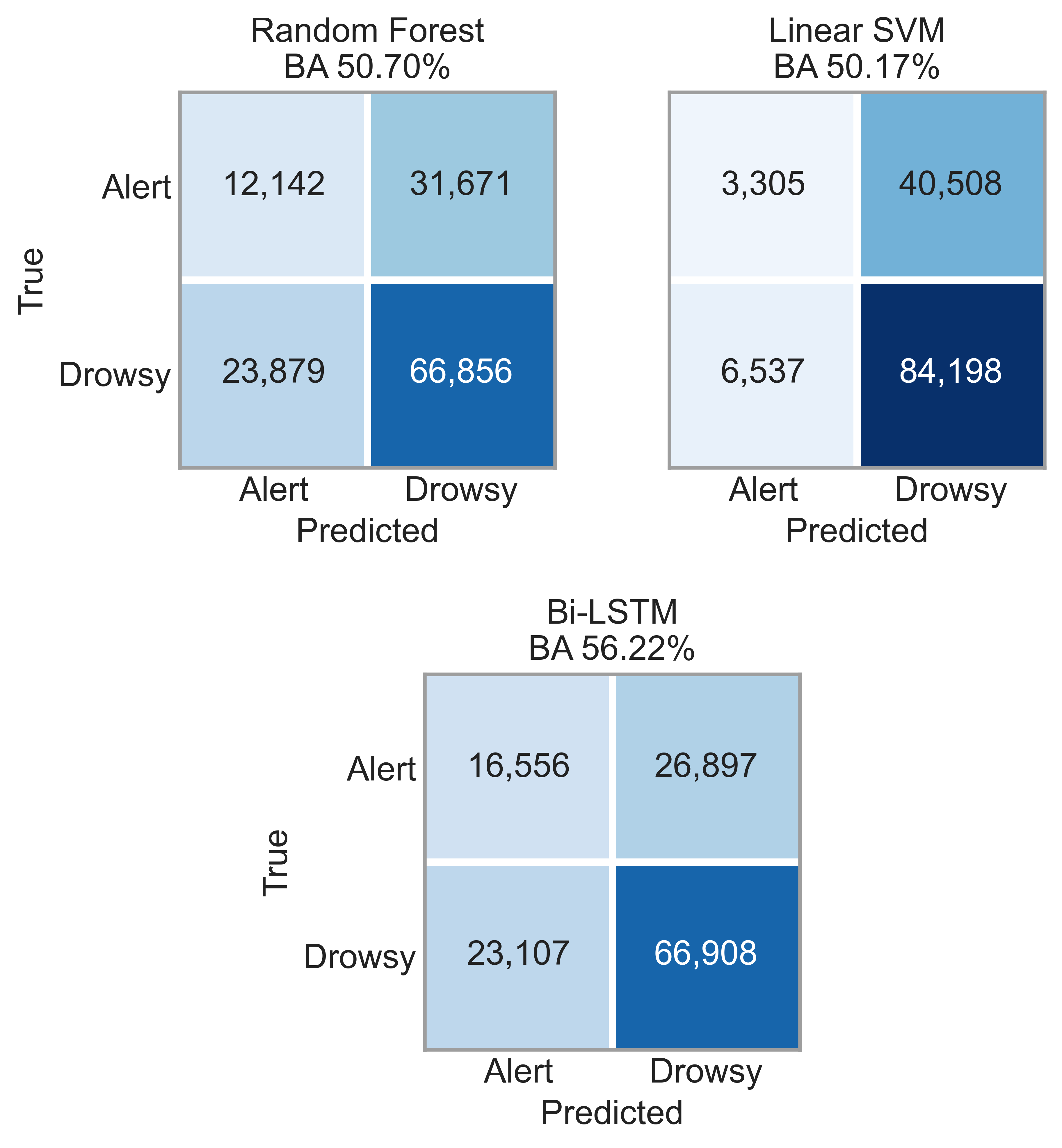}
\caption{Subject-held-out Full Set confusion matrices for Random Forest, Linear SVM, and Bi-LSTM.}
\label{fig:heldout_confusion}
\vspace{10pt}
\end{figure}

\begin{table}[t]
\centering
\small
\caption{Static-classifier results on held-out UTA-RLDD subjects and NTHU-DDD. BA: balanced accuracy; DR: drowsy recall; AR: alert recall.}
\label{tab:recall}
\resizebox{\columnwidth}{!}{%
\begin{tabular}{llrrrrrr}
\toprule
 & & \multicolumn{3}{c}{UTA-RLDD (held out)} &
 \multicolumn{3}{c}{NTHU-DDD} \\
\cmidrule(lr){3-5}\cmidrule(lr){6-8}
Model & Features & BA & DR & AR & BA & DR & AR \\
\midrule
RF  & EAR + MAR & 53.35 & 77.83 & 28.87 & 51.32 & 81.43 & 21.20 \\
RF  & Full Set  & 50.70 & 73.68 & 27.71 & 50.41 & 97.19 & 3.64 \\
DT  & EAR + MAR & 52.73 & 67.58 & 37.88 & 50.80 & 74.34 & 27.27 \\
DT  & Full Set  & 51.75 & 66.63 & 36.86 & 47.69 & 82.62 & 12.75 \\
LR  & EAR + MAR & 50.24 & 99.34 & 1.14  & 51.17 & 99.99 & 2.35 \\
LR  & Full Set  & 50.84 & 88.05 & 13.62 & 50.44 & 99.98 & 0.90 \\
SVM & EAR + MAR & 49.90 & 99.73 & 0.08  & 50.72 & 100.00 & 1.44 \\
SVM & Full Set  & 50.17 & 92.80 & 7.54  & 50.41 & 99.98 & 0.84 \\
\bottomrule
\end{tabular}
}
\end{table}

Across all five models and seven feature sets, subject-held-out balanced accuracy ranges from 48.4\% to 58.3\% (Figure~\ref{fig:heldout_models}).
The best static result is the Random Forest with EAR + MAR at 53.35\%.
Table~\ref{tab:recall} and Figure~\ref{fig:heldout_confusion} show that the tree-based models recall 66.6--77.8\% of drowsy frames but only 27.7--37.9\% of alert frames.
The linear models are more extreme, recalling 88.1--99.7\% of drowsy frames and only 0.1--13.6\% of alert frames.
For example, the Full Set Linear SVM reaches 65.0\% ordinary accuracy, close to the 67.4\% obtained by always predicting drowsy.
Ordinary accuracy therefore obscures the class-specific failure.

The same bias appears in the NTHU-DDD transfer experiment.
Across the four static classifiers and seven feature sets, balanced accuracy ranges from 47.69\% to 52.25\%.
The Full Set Random Forest reaches 50.41\%, with 97.19\% drowsy recall and 3.64\% alert recall; its 54.80\% ordinary accuracy is almost identical to the 54.69\% all-drowsy baseline.
Adding head pose reduces alert recall from 21.20\% to 3.64\% for Random Forest and from 27.27\% to 12.75\% for Decision Tree.
Because labels, acquisition conditions, and class priors differ between datasets, this experiment demonstrates limited transfer but cannot attribute it to head pose alone.

Complete subject-held-out and NTHU-DDD results are provided in Tables~\ref{tab:s1}--\ref{tab:s2} of the appendix, with per-driver results and additional confusion matrices in Figures~\ref{fig:s1}--\ref{fig:s3}.

\subsection{Does head pose help?}
\label{sec:res-answer}

Within the evaluated pipeline, absolute head-pose angles do not provide a consistent benefit on unseen recordings or drivers.
They produce a 33.66-point gain when frames are split randomly, but this gain is absent across the grouped evaluations.
Across six partitions for each grouped protocol, adding head pose reduces recording-held-out balanced accuracy every time, while its subject-held-out effect ranges from $-2.65$ to $+2.65$ points.
Alternative angle encodings produce similar results, indicating that pitch wraparound does not explain the observed protocol sensitivity.

Appendices~\ref{sec:s6} and~\ref{sec:s7} further clarify the likely mechanism.
Appendix~\ref{sec:s6} shows that the result persists across repeated grouped partitions and alternative angle encodings, while Appendix~\ref{sec:s7} shows that head pose predicts recording and driver identity substantially better than EAR + MAR and exhibits greater variation between recordings than between fatigue classes. These results support recording-specific camera placement and habitual posture as explanations for the random-frame gain, although they do not establish these factors as the only possible mechanisms.

The evidence therefore answers the title question narrowly.
The evaluated absolute-angle representation does not consistently improve this pipeline on unseen recordings or drivers.
This does not establish that calibrated, relative, or temporal forms of head pose are ineffective.
It shows that a feature gain confined to flexible models and random-frame evaluation should not be attributed to fatigue without grouped evaluation and held-out evidence.

\subsection{Limitations}
\label{sec:limitations}

The main tables report one partition per grouped protocol, while Appendix~\ref{sec:s6} reports five additional partitions, giving six in total for each protocol.
These repetitions reduce dependence on the main partitions but do not capture variation from model retraining.
Because grouped performance remains near chance, we cannot determine whether a stronger transferable detector using PERCLOS, blink duration, yawn frequency, or pose dynamics would benefit from head pose.
Frame labels are inherited from recordings, and the positive class combines low vigilance and drowsiness.

Recentered-pitch and sine/cosine encodings do not change the observed pattern.
However, calibrated pose, relative normalization, MediaPipe's pose matrix, angular velocity, and nod frequency were not evaluated.
Source frame rates, timestamps, and detection gaps were not retained, so the 30-observation windows do not represent a uniform duration.
The Bi-LSTM also differs from the static models in its training subjects, scaling, and prediction unit, while its random-window baseline allows overlapping windows to cross partitions.
Finally, our processed NTHU-DDD feature table does not retain the image file names, which encode subject and scenario; its evaluation should therefore be interpreted as a transfer diagnostic rather than a directly comparable benchmark result.

%%%%%%%%%%%%%%%%%%%%%%%%%%%%%%%%%%%%%%%%%%%%%%%%%%%%%%%%%%%%%%%%%%%%%%%%%%%%%%

\section{Conclusion}
\label{sec:conclusion}

This study examined whether absolute head-pose angles improve fatigue detection on unseen recordings and drivers.
Adding head pose to EAR and MAR increased Random Forest balanced accuracy from 54.46\% to 88.12\% under random-frame splitting, but produced no consistent benefit across repeated recording- or subject-held-out partitions.
Alternative angle encodings yielded similar results, while identity probes showed that head pose carries substantially more recording- and driver-specific information than EAR and MAR.

These findings apply to the evaluated absolute Euler-angle representations and do not establish that every form of head pose is ineffective.
They show that recording-specific information can make a feature appear highly useful under random-frame evaluation without improving generalization to unseen recordings or drivers.
Feature claims in fatigue detection should therefore be supported by grouped evaluation and evidence measured on held-out data.
\balance

{

    \small

    \bibliographystyle{ieeenat_fullname}

    \bibliography{references}

}

%%%%%%%%%%%%%%%%%%%%%%%%%%%%%%%%%%%%%%%%%%%%%%%%%%%%%%%%%%%%%%%%%%%%%%%%
% APPENDIX (formerly the supplementary material)
% Single-column, with the supplement's S-numbering kept
% (Section S1, Table S1, Figure S1).
%%%%%%%%%%%%%%%%%%%%%%%%%%%%%%%%%%%%%%%%%%%%%%%%%%%%%%%%%%%%%%%%%%%%%%%%
\clearpage
\nobalance
\onecolumn
\appendix
\renewcommand{\thesection}{S\arabic{section}}
\renewcommand{\thetable}{S\arabic{table}}
\renewcommand{\thefigure}{S\arabic{figure}}
% keep hyperref links unique after resetting the counters
\renewcommand{\theHsection}{S\arabic{section}}
\renewcommand{\theHtable}{S\arabic{table}}
\renewcommand{\theHfigure}{S\arabic{figure}}
\setcounter{section}{0}
\setcounter{table}{0}
\setcounter{figure}{0}

% Shows a labeled box in place of a missing figure file.
\newcommand{\suppfigure}[2][]{%
  \IfFileExists{#2}{%
    \includegraphics[#1]{#2}%
  }{%
    \fbox{%
      \parbox[c][2.15in][c]{0.94\linewidth}{%
        \centering
        Missing figure file:\\[3pt]
        \texttt{\detokenize{#2}}%
      }%
    }%
  }%
}

% Note placed directly below a table.
\newcommand{\tablenote}[1]{\par\vspace{2pt}{\footnotesize #1\par}}

\section*{\Large Appendix}

This appendix provides detailed results supporting the main text.
Sections~S1--S5 report the complete subject-held-out static-classifier results, NTHU-DDD transfer results, Bi-LSTM feature combinations, per-driver results, confusion matrices, and training curves.
Section~S6 evaluates the main partition and five additional partitions for each grouped protocol and compares alternative head-pose encodings.
Section~S7 investigates recording-specific information through variance analysis, recording- and driver-identification probes, and the prediction patterns of familiar drivers.

All metrics are reported as percentages.
Accuracy is abbreviated as Acc., balanced accuracy as Bal. acc., drowsy recall as Drowsy rec., and alert recall as Alert rec.
Precision and F1 treat drowsy as the positive class.
As in the main text, balanced accuracy is the primary metric because ordinary accuracy, precision, and F1 can remain high when a model strongly favors the majority drowsy class.

\section{Static classifiers on subject-held-out UTA-RLDD data}

\begin{table}[H]
\centering
\caption{Static classifiers on the 12 subject-held-out UTA-RLDD test drivers, sorted by balanced accuracy.}
\label{tab:s1}
\small
\setlength{\tabcolsep}{6pt}
\scalebox{0.85}{
\begin{tabular}{llrrrrrr}
\toprule
Classifier & Feature set & Acc. & Bal. acc. & Precision & Drowsy rec. & Alert rec. & F1 \\
\midrule
Random Forest & EAR + MAR & 61.89 & 53.35 & 69.38 & 77.83 & 28.87 & 73.36 \\
Decision Tree & EAR Only & 57.89 & 52.76 & 69.28 & 67.47 & 38.05 & 68.37 \\
Decision Tree & EAR + MAR & 57.91 & 52.73 & 69.26 & 67.58 & 37.88 & 68.41 \\
Random Forest & EAR Only & 58.14 & 52.63 & 69.17 & 68.42 & 36.83 & 68.79 \\
Decision Tree & Full Set & 56.94 & 51.75 & 68.61 & 66.63 & 36.86 & 67.61 \\
Decision Tree & EAR + Head Pose & 56.84 & 51.31 & 68.31 & 67.17 & 35.46 & 67.73 \\
Random Forest & EAR + Head Pose & 59.13 & 51.26 & 68.19 & 73.83 & 28.69 & 70.90 \\
Logistic Regression & Full Set & 63.82 & 50.84 & 67.86 & 88.05 & 13.62 & 76.65 \\
Random Forest & Full Set & 58.71 & 50.70 & 67.86 & 73.68 & 27.71 & 70.65 \\
Random Forest & Head Pose Only & 58.52 & 50.62 & 67.81 & 73.28 & 27.97 & 70.44 \\
Logistic Regression & EAR + MAR & 67.36 & 50.24 & 67.54 & 99.34 & 1.14 & 80.41 \\
Logistic Regression & EAR + Head Pose & 63.34 & 50.19 & 67.53 & 87.89 & 12.49 & 76.38 \\
Linear SVM & Full Set & 65.03 & 50.17 & 67.52 & 92.80 & 7.54 & 78.16 \\
Decision Tree & Head Pose Only & 55.85 & 50.02 & 67.45 & 66.73 & 33.31 & 67.09 \\
Logistic Regression & EAR Only & 67.22 & 50.01 & 67.44 & 99.37 & 0.65 & 80.35 \\
Logistic Regression & MAR Only & 67.44 & 50.00 & 67.44 & 100.00 & 0.00 & 80.55 \\
Linear SVM & MAR Only & 67.44 & 50.00 & 67.44 & 100.00 & 0.00 & 80.55 \\
Random Forest & MAR Only & 55.72 & 49.96 & 67.41 & 66.48 & 33.44 & 66.94 \\
Decision Tree & MAR Only & 55.65 & 49.94 & 67.40 & 66.30 & 33.59 & 66.84 \\
Linear SVM & EAR + MAR & 67.28 & 49.90 & 67.39 & 99.73 & 0.08 & 80.43 \\
Linear SVM & EAR Only & 67.26 & 49.88 & 67.39 & 99.71 & 0.06 & 80.42 \\
Linear SVM & Head Pose Only & 67.13 & 49.80 & 67.35 & 99.49 & 0.12 & 80.32 \\
Linear SVM & MAR + Head Pose & 67.09 & 49.77 & 67.34 & 99.43 & 0.12 & 80.30 \\
Linear SVM & EAR + Head Pose & 64.42 & 49.45 & 67.18 & 92.37 & 6.53 & 77.78 \\
Logistic Regression & Head Pose Only & 66.45 & 49.34 & 67.14 & 98.41 & 0.27 & 79.83 \\
Logistic Regression & MAR + Head Pose & 66.34 & 49.27 & 67.11 & 98.22 & 0.31 & 79.74 \\
Random Forest & MAR + Head Pose & 57.40 & 49.04 & 66.86 & 73.03 & 25.04 & 69.81 \\
Decision Tree & MAR + Head Pose & 54.54 & 48.38 & 66.37 & 66.05 & 30.71 & 66.21 \\
\bottomrule
\end{tabular}}
\end{table}

The complete comparison reinforces the class-specific pattern summarized in the main text. Subject-held-out balanced accuracy is close to the 50\% reference for every static configuration, ranging from 48.38\% to 53.35\%. The strongest static result is Random Forest with EAR + MAR, which excludes head pose. Several linear configurations attain ordinary accuracy above 63\% and drowsy-class F1 near 80\% but obtain approximately 50\% balanced accuracy because they identify almost no alert frames. These results illustrate why ordinary accuracy and positive-class F1 are insufficient for this imbalanced test set.

\section{Static classifiers transferred to NTHU-DDD}

\begin{table}[H]
\centering
\caption{Static classifiers trained on UTA-RLDD and evaluated on the processed NTHU-DDD images, sorted by balanced accuracy.}
\label{tab:s2}
\small
\setlength{\tabcolsep}{6pt}
\scalebox{0.85}{
\begin{tabular}{llrrrrrr}
\toprule
Classifier & Feature set & Acc. & Bal. acc. & Precision & Drowsy rec. & Alert rec. & F1 \\
\midrule
Logistic Regression & EAR Only & 56.73 & 52.25 & 55.83 & 99.96 & 4.54 & 71.65 \\
Decision Tree & EAR Only & 53.77 & 51.89 & 56.03 & 71.93 & 31.85 & 62.99 \\
Random Forest & EAR Only & 53.78 & 51.83 & 55.97 & 72.67 & 30.98 & 63.24 \\
Linear SVM & EAR Only & 56.09 & 51.54 & 55.47 & 100.00 & 3.08 & 71.36 \\
Random Forest & EAR + MAR & 54.14 & 51.32 & 55.51 & 81.43 & 21.20 & 66.01 \\
Logistic Regression & EAR + MAR & 55.75 & 51.17 & 55.28 & 99.99 & 2.35 & 71.20 \\
Decision Tree & Head Pose Only & 53.63 & 50.94 & 55.29 & 79.59 & 22.29 & 65.25 \\
Random Forest & MAR + Head Pose & 54.80 & 50.82 & 55.13 & 93.22 & 8.41 & 69.29 \\
Decision Tree & EAR + MAR & 53.01 & 50.80 & 55.23 & 74.34 & 27.27 & 63.38 \\
Linear SVM & EAR + MAR & 55.35 & 50.72 & 55.05 & 100.00 & 1.44 & 71.01 \\
Logistic Regression & EAR + Head Pose & 55.23 & 50.59 & 54.99 & 99.96 & 1.22 & 70.95 \\
Random Forest & Head Pose Only & 54.52 & 50.59 & 55.01 & 92.45 & 8.72 & 68.98 \\
Linear SVM & EAR + Head Pose & 55.17 & 50.52 & 54.96 & 99.98 & 1.07 & 70.93 \\
Logistic Regression & Full Set & 55.09 & 50.44 & 54.91 & 99.98 & 0.90 & 70.89 \\
Linear SVM & Full Set & 55.07 & 50.41 & 54.90 & 99.98 & 0.84 & 70.88 \\
Random Forest & Full Set & 54.80 & 50.41 & 54.91 & 97.19 & 3.64 & 70.17 \\
Random Forest & EAR + Head Pose & 54.51 & 50.28 & 54.84 & 95.32 & 5.24 & 69.63 \\
Logistic Regression & Head Pose Only & 54.88 & 50.21 & 54.80 & 99.99 & 0.42 & 70.80 \\
Linear SVM & Head Pose Only & 54.86 & 50.19 & 54.79 & 100.00 & 0.37 & 70.79 \\
Decision Tree & MAR + Head Pose & 52.99 & 50.18 & 54.81 & 80.11 & 20.26 & 65.09 \\
Decision Tree & EAR + Head Pose & 53.39 & 50.11 & 54.76 & 85.09 & 15.12 & 66.63 \\
Logistic Regression & MAR + Head Pose & 54.74 & 50.05 & 54.72 & 100.00 & 0.11 & 70.73 \\
Linear SVM & MAR + Head Pose & 54.72 & 50.03 & 54.71 & 100.00 & 0.06 & 70.73 \\
Logistic Regression & MAR Only & 54.69 & 50.00 & 54.69 & 100.00 & 0.00 & 70.71 \\
Linear SVM & MAR Only & 54.69 & 50.00 & 54.69 & 100.00 & 0.00 & 70.71 \\
Random Forest & MAR Only & 50.06 & 48.05 & 53.34 & 69.37 & 26.74 & 60.31 \\
Decision Tree & MAR Only & 50.03 & 48.04 & 53.33 & 69.23 & 26.84 & 60.25 \\
Decision Tree & Full Set & 50.96 & 47.69 & 53.34 & 82.62 & 12.75 & 64.83 \\
\bottomrule
\end{tabular}}
\end{table}

The external results show limited transfer across all classifiers and feature sets: balanced accuracy ranges from 47.69\% to 52.25\%. EAR Only gives the four highest balanced-accuracy values, whereas the Full Set does not improve transfer for any classifier. The recalls reveal substantial majority-class bias, especially for the linear models and pose-containing Random Forest configurations. Because the processed NTHU-DDD export does not retain the image file names, which encode subject and scenario, these values are interpreted only as an external transfer diagnostic and not as a directly comparable NTHU-DDD benchmark.

\section{Bi-LSTM on subject-held-out UTA-RLDD data}

\begin{table}[H]
\centering
\caption{Bi-LSTM results on the 12 subject-held-out UTA-RLDD test drivers, scored on windows.}
\label{tab:s3}
\small
\setlength{\tabcolsep}{6pt}
\begin{tabular}{lrrrr}
\toprule
Feature set & Acc. & Bal. acc. & Drowsy rec. & Alert rec. \\
\midrule
EAR Only & 64.12 & 52.21 & 86.35 & 18.07 \\
MAR Only & 65.05 & 49.37 & 94.33 & 4.41 \\
EAR + MAR & 67.58 & 58.32 & 84.86 & 31.78 \\
Head Pose Only & 57.45 & 49.59 & 72.12 & 27.06 \\
MAR + Head Pose & 56.19 & 48.66 & 70.25 & 27.08 \\
EAR + Head Pose & 62.05 & 53.17 & 78.61 & 27.74 \\
Full Set & 62.53 & 56.22 & 74.33 & 38.10 \\
\bottomrule
\end{tabular}
\end{table}

EAR + MAR gives the highest subject-held-out Bi-LSTM balanced accuracy at 58.32\%, while adding head pose in the Full Set lowers the point estimate to 56.22\%. The Full Set obtains higher alert recall but lower drowsy recall, so no single class-specific metric establishes a consistent advantage from head pose. These values correspond to the original epoch-20 models; as reported in the main text, validation-selected checkpoints from nominally identical reruns perform near the 50\% balanced-accuracy reference. The table should therefore be read as a complete report of the original feature ablation rather than evidence of a stable temporal-model improvement.

\section{Per-subject results}

\begin{figure}[H]
\centering
\suppfigure[width=0.602\linewidth]{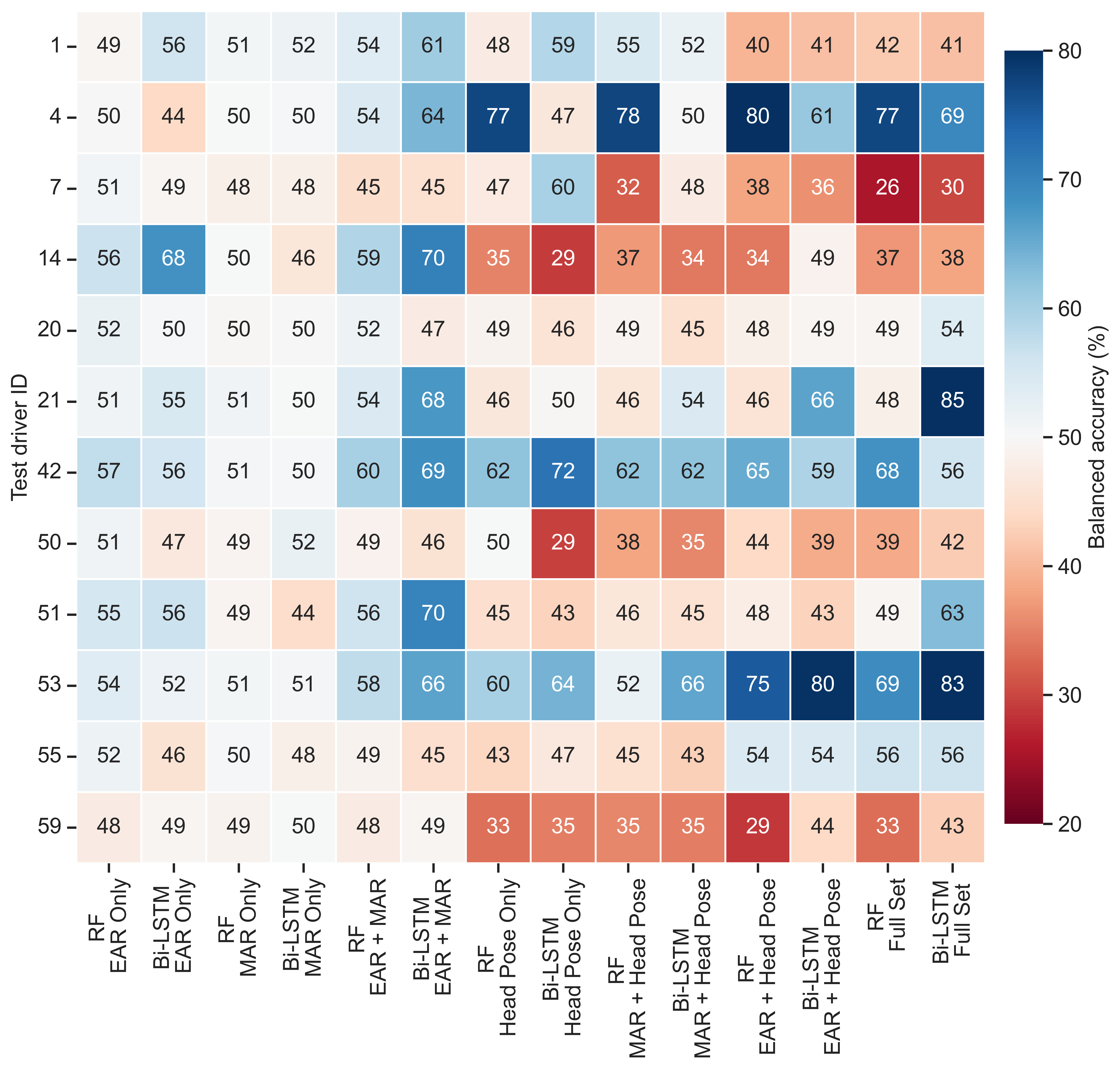}
\caption{Balanced accuracy for each of the 12 subject-held-out drivers by model and feature set. RF: Random Forest}
\label{fig:s1}
\end{figure}

Figure~\ref{fig:s1} exposes the variation hidden by pooled frame-level scores. Each cell is calculated for one held-out driver, so the figure indicates whether a pooled result is broadly shared or driven by a smaller subset of drivers. It is descriptive and refers to the main-text partition; Section~\ref{sec:s6} repeats the subject-held-out comparison over five additional partitions.

\section{Additional confusion matrices and training curves}

\begin{figure}[H]
\centering
\suppfigure[width=0.56\linewidth]{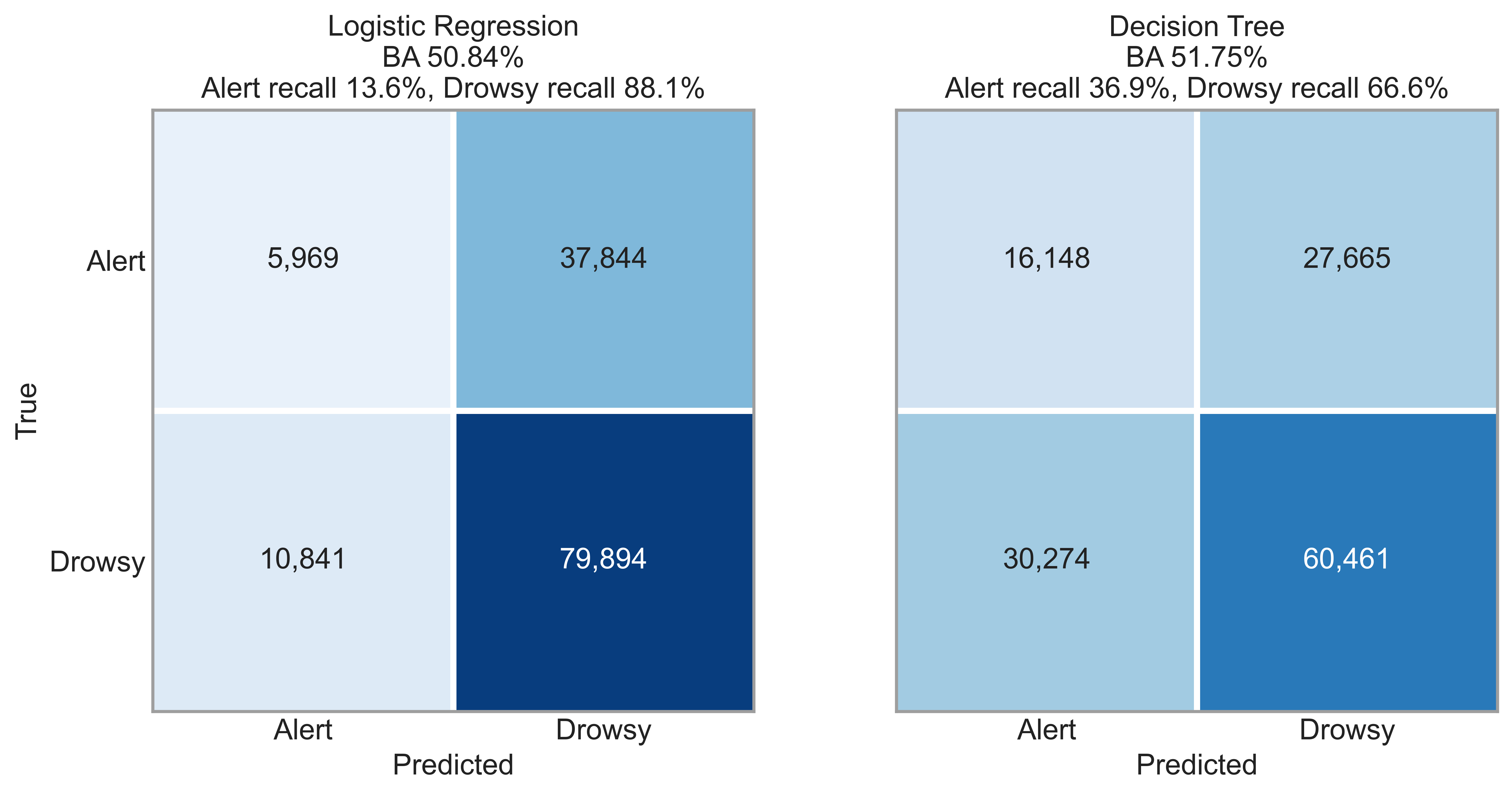}
\caption{Full Set confusion matrices for Logistic Regression and Decision Tree on the 12 subject-held-out UTA-RLDD drivers.}
\label{fig:s2}
\end{figure}

Figure~\ref{fig:s2} complements the Random Forest, Linear SVM, and Bi-LSTM confusion matrices in the main text. Together, the matrices show that similar balanced-accuracy values can arise from different class-specific error patterns, and that apparently reasonable ordinary accuracy may coexist with weak alert recognition.

\begin{figure}[H]
\centering
\suppfigure[width=0.76\linewidth]{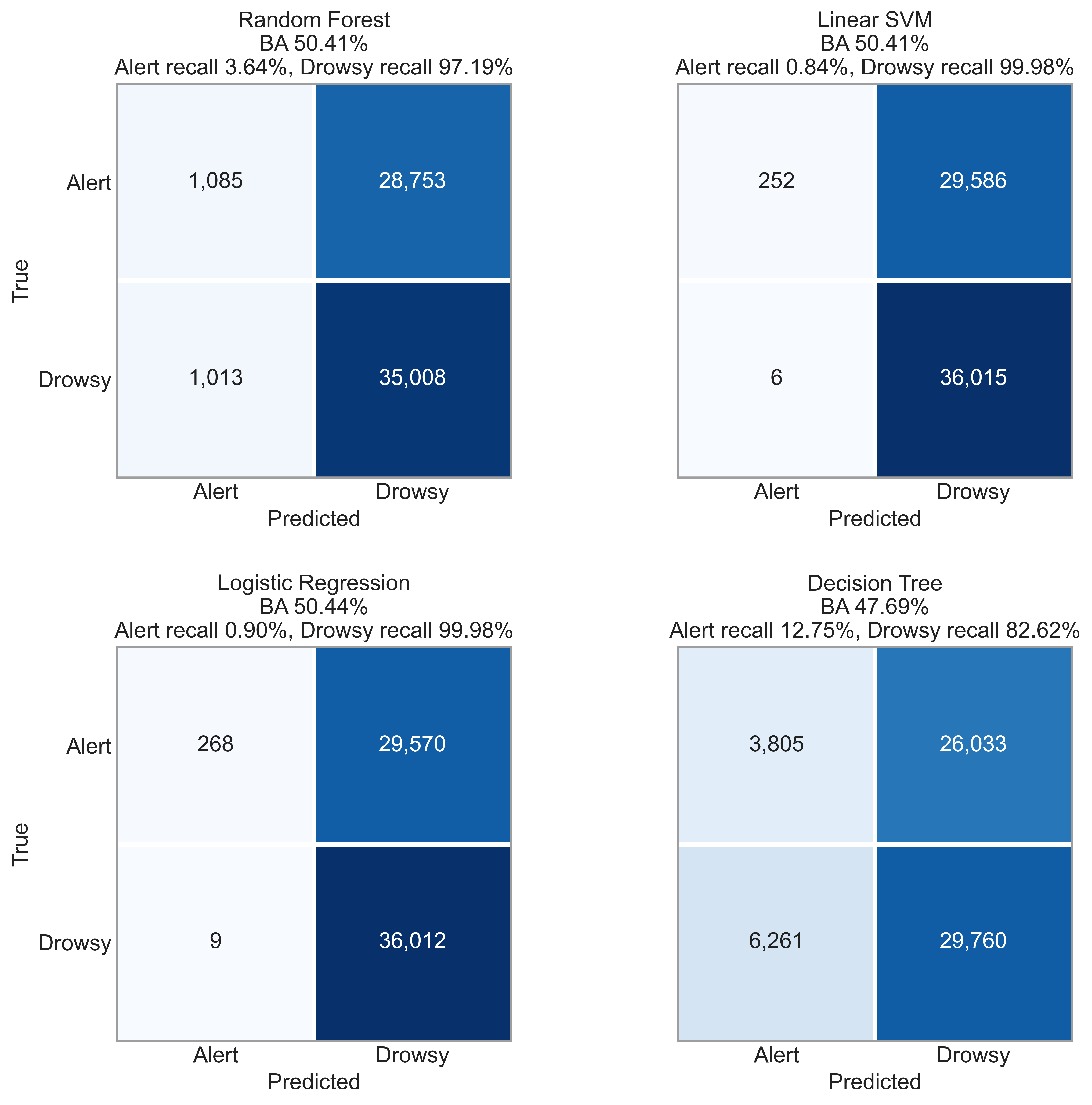}
\caption{Full Set confusion matrices for models trained on UTA-RLDD and evaluated on NTHU-DDD.}
\label{fig:s3}
\end{figure}

Figure~\ref{fig:s3} makes the external-transfer failure mode explicit. Most models favor the drowsy class, consistent with the recalls in Table~\ref{tab:s2}; the figure is included to show prediction behavior rather than to claim a direct benchmark comparison between the two datasets.

\begin{figure}[H]
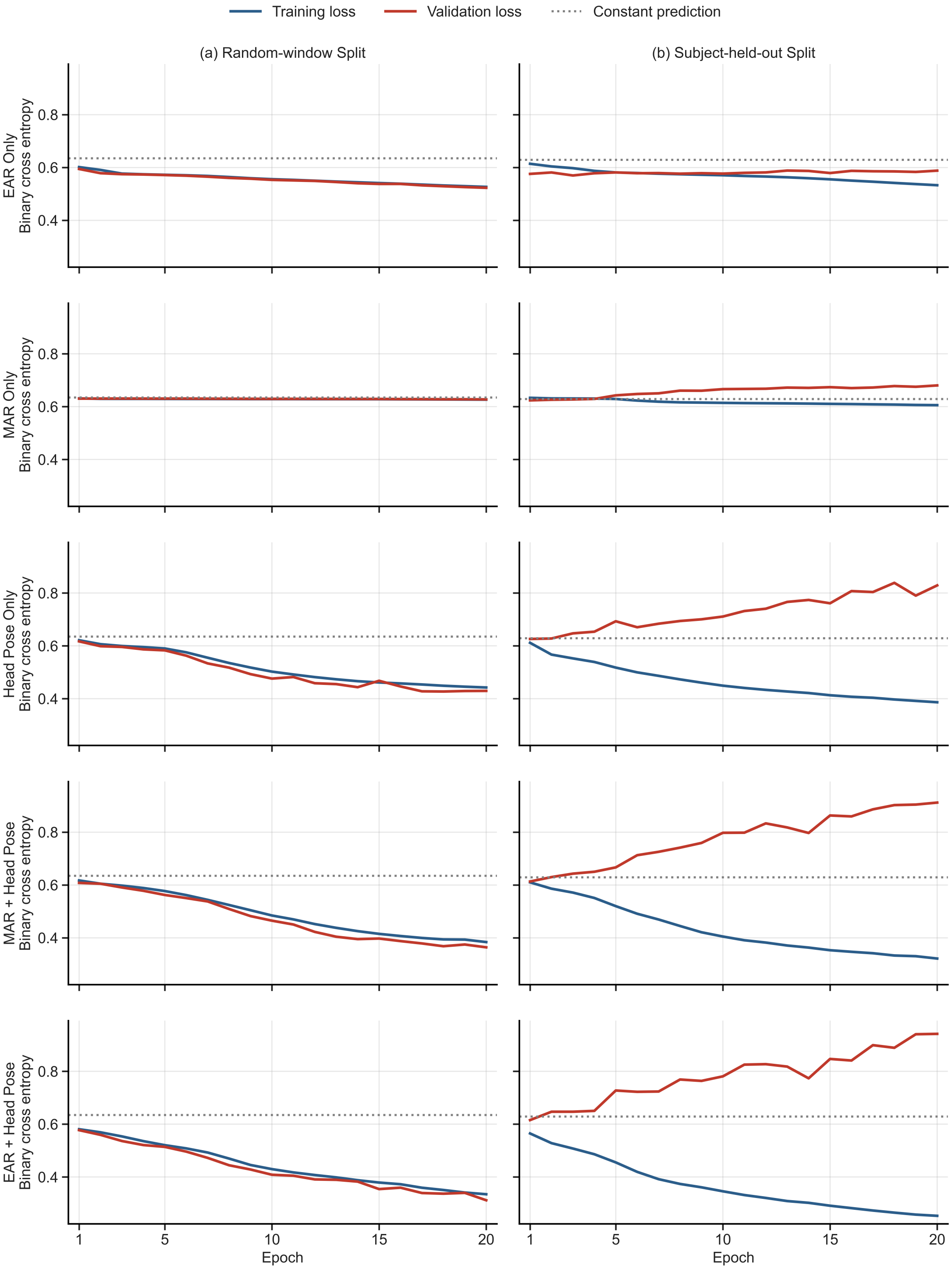

\centering
\suppfigure[width=0.829\linewidth]{Figures/FigS4.png}
\caption{Bi-LSTM loss curves for the five feature sets not shown in Figure~\ref{fig:training_losses}. Left: random-window evaluation. Right: subject-held-out evaluation.}
\label{fig:s4}
\end{figure}

These curves complement the two feature sets shown in Figure~\ref{fig:training_losses}. They provide the remaining optimization traces but do not alter the principal interpretation: random-window validation can appear favorable when overlapping observations cross partitions, whereas subject-held-out validation more directly tests transfer to unseen drivers.

%%%%%%%%%%%%%%%%%%%%%%%%%%%%%%%%%%%%%%%%%%%%%%%%%%%%%%%%%%%%%%%%%%%%%%%%%%%%%%
\section{Repeated grouped partitions and alternative angle encodings}
\label{sec:s6}

The main text reports one realization per grouped partition. However, to assess how head-pose comparisons depend on partition choice, the subject-held-out comparison was repeated across five additional partitions, and the recording-held-out comparison across five additional seeds. For the subject-held-out partitions, the 60 drivers were shuffled once (seed 42) and divided into five groups of 12, so that each driver is held out exactly once (Table~\ref{tab:s7}). Each additional recording-held-out partition holds out 20\% of recordings. Because the extracted pitch lies within 30$^\circ$ of $\pm$180$^\circ$ for 98.6\% of frames, the subject-held-out partitions and the random-frame split also compare the raw Euler angles with two alternative encodings: recentered pitch, computed as (pitch mod 360) $-$ 180, and the sine and cosine of all three angles. All runs use the Random Forest configuration of the main text.

\begin{table}[H]
\centering
\caption{Random Forest balanced accuracy on the main-text subject-held-out partition and five additional partitions of 12 drivers.}
\label{tab:s4}
\small
\setlength{\tabcolsep}{6pt}
\begin{tabular}{lrrrrr}
\toprule
Partition & EAR + MAR & \multicolumn{3}{c}{Full Set} & Difference \\
\cmidrule(lr){3-5}
 & & Raw & Recentered pitch & Sin/cos & \\
\midrule
Main text & 53.35 & 50.70 & 50.77 & 51.11 & $-$2.65 \\
Partition 1 & 51.93 & 52.59 & 52.36 & 52.28 & $+$0.66 \\
Partition 2 & 51.93 & 54.06 & 53.43 & 53.42 & $+$2.13 \\
Partition 3 & 53.33 & 55.98 & 55.96 & 56.01 & $+$2.65 \\
Partition 4 & 52.28 & 52.26 & 52.34 & 51.47 & $-$0.02 \\
Partition 5 & 53.85 & 51.70 & 51.90 & 51.53 & $-$2.15 \\
\midrule
Mean of partitions 1--5 & 52.66 & 53.32 & 53.20 & 52.94 & $+$0.65 \\
\bottomrule
\end{tabular}
\tablenote{Difference is the Full Set with raw angles minus EAR + MAR.}
\end{table}

\begin{table}[H]
\centering
\caption{Random Forest balanced accuracy on the main-text recording-held-out partition (seed 42) and five additional partitions.}
\label{tab:s5}
\small
\setlength{\tabcolsep}{6pt}
\begin{tabular}{lrrr}
\toprule
Seed & EAR + MAR & Full Set & Difference \\
\midrule
42 & 50.52 & 47.22 & $-$3.30 \\
1 & 53.15 & 52.88 & $-$0.27 \\
2 & 54.68 & 51.22 & $-$3.46 \\
3 & 51.93 & 50.82 & $-$1.11 \\
4 & 50.18 & 49.42 & $-$0.76 \\
5 & 51.34 & 50.15 & $-$1.19 \\
\midrule
Mean of seeds 1--5 & 52.26 & 50.90 & $-$1.36 \\
\bottomrule
\end{tabular}
\tablenote{Difference is the Full Set with raw angles minus EAR + MAR.}
\end{table}

\begin{table}[H]
\centering
\caption{Random Forest balanced accuracy under random-frame splitting (the main-text 80/20 split) with each angle encoding.}
\label{tab:s6}
\small
\setlength{\tabcolsep}{6pt}
\begin{tabular}{lr}
\toprule
Feature set & Bal. acc. \\
\midrule
EAR + MAR & 54.46 \\
Full Set, raw angles & 88.12 \\
Full Set, recentered pitch & 88.18 \\
Full Set, sin/cos angles & 88.18 \\
\bottomrule
\end{tabular}
\end{table}

\begin{table}[H]
\centering
\caption{UTA-RLDD driver IDs in each subject-level partition.}
\label{tab:s7}
\small
\setlength{\tabcolsep}{6pt}
\begin{tabular}{ll}
\toprule
Partition & Driver IDs \\
\midrule
Main text, test & 1, 4, 7, 14, 20, 21, 42, 50, 51, 53, 55, 59 \\
Main text, Bi-LSTM validation & 24, 30, 35, 37, 38, 49, 54, 58 \\
Partition 1 & 6, 8, 18, 19, 25, 28, 29, 40, 45, 51, 56, 60 \\
Partition 2 & 5, 21, 26, 30, 32, 38, 43, 49, 50, 53, 55, 58 \\
Partition 3 & 4, 10, 16, 17, 22, 24, 27, 31, 33, 35, 41, 57 \\
Partition 4 & 1, 7, 11, 12, 20, 23, 36, 39, 42, 47, 52, 54 \\
Partition 5 & 2, 3, 9, 13, 14, 15, 34, 37, 44, 46, 48, 59 \\
\bottomrule
\end{tabular}
\end{table}

Across the six subject-held-out partitions, adding head pose to EAR + MAR changed balanced accuracy by $-$2.65 to $+$2.65 points, with a mean of $+$0.65 points over the five additional partitions and no consistent direction, as shown in Table~\ref{tab:s4}; scores ranged from 50.70\% to 56.01\%. Across all six recording-held-out partitions, adding head pose reduced balanced accuracy by 0.27 to 3.46 points (Table~\ref{tab:s5}). With random-frame splitting, the Full Set scored 88.12\% to 88.18\% with all three encodings, versus 54.46\% for EAR + MAR (Table~\ref{tab:s6}). Therefore, the large random-frame gain does not depend on the pitch wraparound, and the lack of a consistent grouped-evaluation benefit is not specific to the main-text partitions.

%%%%%%%%%%%%%%%%%%%%%%%%%%%%%%%%%%%%%%%%%%%%%%%%%%%%%%%%%%%%%%%%%%%%%%%%%%%%%%
\section{Recording-specific information in head-pose features}
\label{sec:s7}

Section~\ref{sec:res-answer} suggests absolute head-pose angles may encode recording-specific conditions. We test this with three analyses. First, Table~\ref{tab:s8} reports the variance in each feature attributable to recordings and drivers. Second, a Random Forest predicts recording (178 classes) or driver (60 classes) from EAR + MAR or head pose alone (Table~\ref{tab:s9}). Frames were randomly split 80/20, and 50,000 frames were sampled from each part for training and testing, with at least 20 samples per leaf to limit model size. Third, Table~\ref{tab:s10} groups the main text's recording-held-out test recordings by the labels of the same driver's training recordings.

\begin{table}[H]
\centering
\caption{Share of each feature's variance that lies between recordings and between drivers.}
\label{tab:s8}
\small
\setlength{\tabcolsep}{6pt}
\begin{tabular}{lrr}
\toprule
Feature & Between recordings & Between drivers \\
\midrule
EAR & 0.41 & 0.26 \\
MAR & 0.15 & 0.06 \\
Pitch (recentered) & 0.56 & 0.35 \\
Yaw & 0.65 & 0.38 \\
Roll & 0.25 & 0.17 \\
\bottomrule
\end{tabular}
\end{table}

\begin{table}[H]
\centering
\caption{Accuracy of a Random Forest that identifies the recording or driver of a frame.}
\label{tab:s9}
\small
\setlength{\tabcolsep}{6pt}
\begin{tabular}{lrrrr}
\toprule
Target & EAR + MAR & Head pose, raw & Head pose, sin/cos & Most frequent \\
\midrule
Recording (178 classes) & 9.35 & 52.66 & 53.55 & 1.12 \\
Driver (60 classes) & 12.76 & 54.90 & 56.25 & 2.70 \\
\bottomrule
\end{tabular}
\tablenote{Most frequent is the share of test frames from the most frequent recording or driver.}
\end{table}

Head pose identifies the recording for 52.66\% of test frames and the driver for 54.90\%, compared with 9.35\% and 12.76\% for EAR + MAR and most-frequent-class rates of 1.12\% and 2.70\%. Yaw and recentered pitch also have the largest between-recording share of variance (0.65 and 0.56), compared with 0.41 for EAR and 0.15 for MAR (Table~\ref{tab:s8}).

\begin{table}[H]
\centering
\caption{Random Forest frame accuracy under the main-text recording-held-out partition, grouped by the labels of the same driver's training recordings.}
\label{tab:s10}
\small
\setlength{\tabcolsep}{6pt}
\begin{tabular}{lrrrr}
\toprule
Driver's training recordings & Recordings & Frames & EAR + MAR & Full Set \\
\midrule
Opposite label only & 16 & 55,714 & 58.7 & 50.0 \\
Both labels & 13 & 39,224 & 68.8 & 77.4 \\
Same label only & 2 & 5,424 & 51.0 & 44.7 \\
Driver not in training & 5 & 18,081 & 50.2 & 50.4 \\
\bottomrule
\end{tabular}
\end{table}

Most drivers contribute one alert recording and two drowsy recordings, so held-out recordings may have same-driver training data with only the opposite label. For 16 such recordings, adding head pose drops frame accuracy from 58.7\% to 50.0\%. For 13 recordings whose driver has both labels in training, accuracy rises from 68.8\% to 77.4\%; for five recordings whose driver is absent from training, it is unchanged (50.2\% vs.\ 50.4\%). This pattern suggests predictions follow drivers' training labels, partly explaining the below-chance recording-held-out scores in Section~\ref{sec:res-feature}.

\begin{figure}[H]
\centering
\suppfigure[width=\linewidth]{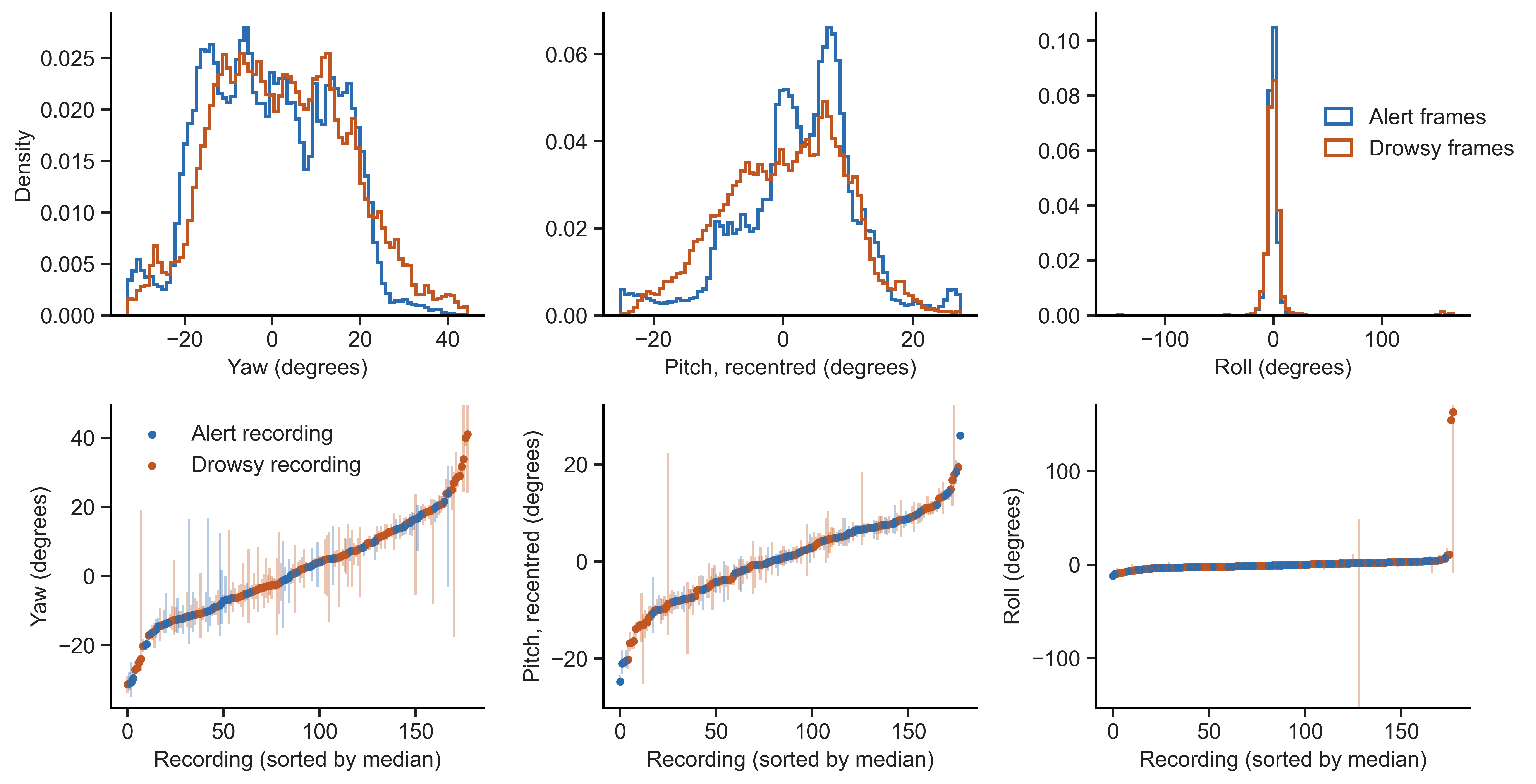}
\caption{Head-pose angles in UTA-RLDD. Top: frame densities for alert and drowsy frames. Bottom: median of each of the 178 recordings, sorted, with bars from the 25th to the 75th percentile.}
\label{fig:s5}
\end{figure}

Figure~\ref{fig:s5} shows the angles by class and recording. Recording medians span about 70$^\circ$ in yaw and 50$^\circ$ in recentered pitch, with standard deviations across recordings of 14.2$^\circ$ and 8.9$^\circ$, respectively. By contrast, the mean recording median differs between alert and drowsy recordings by only 4.3$^\circ$ in yaw and 1.9$^\circ$ in pitch. Two recordings have roll medians near 160$^\circ$, showing a wraparound similar to pitch. Together, these results indicate that absolute head-pose angles primarily distinguish recordings and drivers, rather than fatigue states, supporting the explanation proposed in the main text.

\end{document}